\documentclass[conference,onecolumn,12pt]{IEEEtran}
\IEEEoverridecommandlockouts
\usepackage[letterpaper,margin=1in]{geometry}
\usepackage{cite}
\usepackage{amsmath,amssymb,amsfonts, amsthm}
\usepackage{graphicx, float}
\usepackage{textcomp}
\usepackage{xcolor}
\usepackage{graphics}
\usepackage{csquotes}
\usepackage{subcaption}
\usepackage{multicol}
\usepackage{lipsum}
\usepackage[bookmarks=false]{hyperref}
\usepackage{float}
\usepackage{tabularx}
\usepackage{authblk}
\usepackage{multirow}
\usepackage{tikz}
\usetikzlibrary{matrix}
\usepackage{xparse}
\usepackage{soul}
\usepackage{algorithm}
\usepackage{algpseudocode}
\usepackage{booktabs}
\usepackage{url}

\usepackage{wrapfig}
\def\BibTeX{{\rm B\kern-.05em{\sc i\kern-.025em b}\kern-.08em
    T\kern-.1667em\lower.7ex\hbox{E}\kern-.125emX}}

\ExplSyntaxOn
\NewDocumentCommand{\avercalc}{O{1}+m}{%
  \clist_set:Nn \l_tmpa_clist {#2}%
  \fp_zero:N \l_tmpa_fp
  \clist_map_inline:Nn  \l_tmpa_clist {
    \fp_add:Nn \l_tmpa_fp {##1}
  }
  \fp_eval:n { round(\l_tmpa_fp/\clist_count:N \l_tmpa_clist, #1)} 
}
\ExplSyntaxOff

\newcommand*{\affaddr}[1]{#1} 
\newcommand*{\affmark}[1][*]{\textsuperscript{#1}}
\newcommand*{\email}[1]{\textit{#1}}

\theoremstyle{definition}

\begin{document}

\title{HANS: Hierarchy-Aware Neuro-Symbolic Framework for Mixed Abstraction Labels \\}

\author[]{}

\author{Bipin Chhetri\affmark[1],
 Deepika Giri\affmark[2], Avishek Kadel\affmark[3],  Sandesh Poudel\affmark[4], Akbar Siami Namin\affmark[1]\\
\affaddr{Department of Computer Science\affmark[1]}, 
\affaddr{Texas Tech University\affmark[1]} \\
\affaddr{Cumberland University\affmark[2]}, 
\affaddr{Yeshiva University\affmark[3]}, 
\affaddr{Wright State University\affmark[4]}\\
\email{\{bipin.chhetri, akbar.namin\IEEEauthorrefmark{2}\}}@ttu.edu, 
 \email{dgiri25@students.cumberland.edu}, \\ \email{akadel@mail.yu.edu}, 
 \email{Poudel.24@wright.edu}, 
}


\maketitle

\begin{abstract}

Hierarchical taxonomies assign labels at different levels of abstraction, mixing broad categories that have class imbalance and parent-child dependency. This paper presents HANS, a Hierarchy-Aware Neuro-Symbolic framework that combines a transformer text encoder with a parent-abstraction prior and a differentiable hierarchy-consistency constraint. HANS supports interchangeable classification, Linear, Kolmogorov-Arnold Network (KAN), Neural ODE, and Hamiltonian heads. We evaluate HANS on the Common Weakness Enumeration (CWE)  descriptions across five abstraction levels. Adding the hierarchy-aware parent prior to the linear classification head improves weighted F1 from 0.719 to 0.762 and  macro F1 from 0.412 to 0.638.
KAN plus logic achieves an accuracy of 0.786 with SecureBERT and 0.796 with RoBERTa. In a representative fixed-test analysis, the learned models produce hierarchy-consistent predictions without a decoding-time constraint. On an ontology-derived abstraction-rank axis, many errors are structurally close to the correct level, yielding 0.924 adjacent-tolerant accuracy against exact accuracy of 0.750--0.792. These results indicate that a low-cost structural prior can be more effective than added encoder or classification-head capacity for small, imbalanced text-classification problems with hierarchical, mixed-granularity supervision.
\end{abstract}


\section{Introduction}

Software vulnerabilities often arise from weaknesses in software and hardware design, implementation, and configuration. CWE\cite{MITRE_CWE} provides a standardized taxonomy of these weaknesses through natural language entries and structured semantic relationships. Specifically, CWE organizes its entries into five distinct abstraction types Pillar, Class, Base, Variant, and Compound representing different weaknesses within its hierarchical taxonomy. Prior approaches suggest that mixed abstraction levels and parent-child dependencies can lead to structural classification errors but also provide useful information for training hierarchy-aware models. Hierarchy-aware RoBERTa models with learnable parent-class information improve vulnerability classification under severe class imbalance\cite{chhetri2026mitigating}, while a CVE-to-CWE mapping experiment reported highly correlated confusion patterns across BERT, SecureBERT, and CySecBERT\cite{kelm2026multi}. Prior approaches, however, lean towards better CWE identification and do not directly predict abstraction type while maintaining parent-child consistency. 
To address this limitation, we propose HANS, a hierarchy-aware neurosymbolic framework  for CWE weakness abstraction classification. Instead of treating the five abstraction labels as independent classes, HANS leverages parent-child relationships within the CWE hierarchy. 
Our contributions are as follows.
\begin{enumerate}
\item We propose HANS, combining a domain-specific transformer, a parent-abstraction prior, and a differentiable parent--child logic constraint with interchangeable linear, Neural ODE, Hamiltonian, and KAN heads.

\item HANS with the linear head improves weighted F1 from 0.719 to 0.762 and macro F1 from 0.412 to 0.638 over non-hierarchical baselines (reaching 0.779 weighted and 0.644 macro F1 with KAN + logic). Gains persist across repeated cross-validation and three encoders, with statistically significant gain on BERT ($p{\le}0.001$).

\item We investigate the effectiveness of classification head architectures, with KAN combined with a logic constraint achieving the highest accuracy on SecureBERT (0.786) and RoBERTa (0.796).


\item We evaluate abstraction errors using ranks derived from CWE ChildOf depth, obtaining 0.924 adjacent-tolerant accuracy versus 0.750--0.792 exact accuracy. We assess results using fold-level tests and three encoders. 
\end{enumerate}

The rest of the paper is organized into the following sections. The related work is discussed in Section \ref{sec:related}. The technical overview of the transformer encoder and classification head architectures is presented in Section \ref{sec:overview}. The formalization of HANS and its neuro-symbolic logic loss are described in Section \ref{sec:method}. Section \ref{sec:experiment} describes dataset preprocessing and training setup. The results across classification heads and encoders are presented in Section \ref{sec:result}. The hierarchy gains and trade-off among heads are discussed in Section \ref{sec:discussion}. Section \ref{sec:conclusion} concludes the paper with future work.

\section{Related work}
\label{sec:related}
 
CWE classification faces severe class imbalance and hierarchical dependencies among fine-grained categories. Domain-specific encoders such as SecureBERT \cite{aghaei2022securebert} provide vector representations tailored to cybersecurity text. Hierarchy-aware RoBERTa models with learnable parent-class representations improve minority class performance in classification settings\cite{chhetri2026mitigating}. Some methods leverage hierarchy-aware structure differently, including a hierarchical framework that maps CVEs to broad CWE classes before routing them to sub-networks for fine-grained classification\cite{simonetto2026knowing}, while  Pan et al.\cite{pan2023fine} exploit structural tree properties to predict vulnerability types, and Zhao et al.\cite{zhao2023hierarchy} integrate a bilateral branch network to jointly resolve extreme class imbalance. In general, hierarchical architectures have been proposed for imbalanced hierarchical text classification with structural entropy and singular smoothing\cite{liu2025hierarchical}. However, no prior vulnerability classification system combines a parent-child hierarchical structure with a differentiable logical constraint and interpretability-focused classification heads for CWE abstraction prediction. Similarly, structural inductive biases have been translated to novel modalities. For instance, \cite{heilig2025port} introduces biases to regulate long-range information propagation in deep graph networks, while \cite{canizares2024hamiltonian} proposes Hamiltonian matching for symplectic neural integrations.




In addition, Neural Ordinary Differential Equations (ODEs) model hidden transformations are optimized through differentiable ODE solvers. Augmented Neural ODEs \cite{dupont2019augmented} expand the latent dimensions to overcome representational limitations. This augmentation enables the models to learn input feature flows in a higher-dimensional space, while second-order formulations analyze the resulting dynamical behavior\cite{norcliffe2020second}. Subsequent advancements extended KANs to continuous-depth dynamical system modeling  through KAN-ODEs, which offer faster neural scaling as well as stronger interpretability and generalizability\cite{koenig2024kan}. KANs have also been applied to time series forecasting under rapidly changing traffic patterns and anomaly detection, both with fewer trainable parameters\cite{vaca2024kolmogorov, zhou2024kan}. Recent work has further analyzed the generalization capabilities of KAN \cite{zhang2025generalization} and established rigorous bounds for basic functions. 



Linear classification heads represent the standard, low-complexity approach for mapping pretrained transformer embeddings to class logits. Recent analyses of linear probing and fine-tuning for classification tasks demonstrate that simple linear heads can provide competitive performance when operating on informative pretrained representations \cite{tomihari2024understanding}.  Linear probes have also been shown to extract calibrated uncertainty signals from LLM hidden states without retraining the  underlying model \cite{radharapu2026calibrating}. 


\section{Technical Background}
\label{sec:overview}

\subsection{Bidirectional Encoder Representations from Transformers}  BERT is a neural network that leverages an attention mechanism to capture contextual relationships among tokens within a sequence \cite{devlin2019bert}. BERT uses a bidirectional self-attention mechanism that learns dense semantic context, making it highly effective for mapping unstructured textual descriptions to meaningful labels, categories, or relationships in classification tasks. RoBERTa\cite{liu2019roberta} improves on BERT by yielding a more robust architecture that removes the next sentence prediction objective during training. 


\subsection{Neural ODE and Hamiltonian}
Neural Ordinary Differential Equations (ODEs) introduce a deep learning framework in which discrete layers are replaced by continuous differential equations using a neural network to parameterize the derivative \cite{chen2018neural}. An ODE solver is then used to determine the evolution of hidden representations between both initial and final times. Neural ODEs can be trained using the adjoint sensitivity method that computes gradients by solving differential equations backward through time. Hamiltonian Neural Networks (HNNs) \cite{greydanus2019hamiltonian} introduce a physics-informed deep learning framework that embeds the law of conservation directly into the network architecture. The HNN approach takes a series of (q,p) coordinates as input, where the model outputs a single scalar quantity representing the system's total energy. 


\subsection{KAN (FastKAN)}
Kolmogorov-Arnold Networks (KANs) \cite{liu2025kan} were introduced as an alternative to traditional multilayer perceptrons, replacing conventional linear weights and fixed activations with learnable one-dimensional spline functions on the network edges. 
FastKAN \cite{li2024kolmogorov} was introduced to accelerate both training and inference by replacing the original third-order B-splines with Gaussian radial basis functions (RBFs) to approximate the learned activation functions. 

\section{Methodology}
\label{sec:method}

\subsection{Mathematical Formalization}

For a weakness instance with token sequence $\mathbf{t}$ and parent-abstraction category $\pi\in\{1,\ldots,6\}$, the encoder produces a contextual representation. We concatenate it with the parent embedding and project the resulting vector to the working dimension $d=256$: 
\begin{align}
\mathbf{h}
    &= \mathrm{SecureBERT}(\mathbf{t})_{\texttt{[CLS]}}
       \in \mathbb{R}^{768}, \\
\mathbf{z}
    &= [\,\mathbf{h};\mathbf{E}_{\mathrm{par}}[\pi]\,]
       \in \mathbb{R}^{792},
       \qquad
       \mathbf{E}_{\mathrm{par}}\in\mathbb{R}^{6\times24}, \\
\mathbf{u}
    &= \mathrm{Drop}\!\left(
       \mathrm{ReLU}\!\left(
       \mathrm{LN}(\mathbf{W}_{p}\mathbf{z}+\mathbf{b}_{p})
       \right)\right)
       \in\mathbb{R}^{d}.
\end{align}

A head $g:\mathbb{R}^{d}\to\mathbb{R}^{d}$ transforms $\mathbf{u}$, after which a linear classifier produces logits for the five abstraction classes:

\begin{equation}
\boldsymbol{\ell}
    = \mathbf{W}_{c}\,
      \mathrm{Drop}\!\left(\mathrm{LN}(g(\mathbf{u}))\right)
      + \mathbf{b}_{c}
      \in\mathbb{R}^{5},
\qquad
\hat{\mathbf{y}}=\mathrm{softmax}(\boldsymbol{\ell}).
\end{equation}

The four heads instantiate $g$ as follows: 
\begin{enumerate}

\item Linear:
$g(\mathbf{u})=\mathbf{u}$.

\item Neural ODE \cite{chen2018neural}:
$g(\mathbf{u})=\mathbf{s}(1)$, where $\mathbf{s}(1)$ is the solution at $t=1$ of 
\begin{equation}
\dot{\mathbf{s}}=f_{\theta}(\mathbf{s}),
\qquad
\mathbf{s}(0)=\mathbf{u},
\end{equation}
with
\begin{equation}
f_{\theta}(\mathbf{s})
=
\mathbf{W}_{3}
\tanh\!\left(
\mathbf{W}_{2}
\tanh(\mathbf{W}_{1}\mathbf{s})
\right).
\end{equation}
The system is integrated using the classical fourth-order Runge--Kutta method \cite{butcher1996history}.

\item Hamiltonian \cite{greydanus2019hamiltonian}:
we split $\mathbf{u}=(\mathbf{q},\mathbf{p})$, where $\mathbf{q},\mathbf{p}\in\mathbb{R}^{d/2}$, and learn a scalar Hamiltonian
$H_{\phi}(\mathbf{q},\mathbf{p})$. The corresponding Hamiltonian dynamics are
\begin{equation}
\dot{\mathbf{q}}
    = \frac{\partial H_{\phi}}{\partial\mathbf{p}},
\qquad
\dot{\mathbf{p}}
    = -\frac{\partial H_{\phi}}{\partial\mathbf{q}}.
\end{equation}
The partial derivatives are computed using automatic differentiation, and the system is integrated using the Runge--Kutta method.

\item KAN \cite{liu2025kan}:
We use the RBF formulation of FastKAN \cite{li2024kolmogorov}. Let $\tilde{\mathbf{u}}=\mathrm{LN}(\mathbf{u})$, and let $c_1,\ldots,c_G$ be a fixed uniform grid on $[-2,2]$, with $G=8$ and $\gamma=(G-1)/4$. 


\end{enumerate}


\subsection{Neuro-symbolic logic loss}
We build a compatibility matrix $\mathbf{M}\in\{0,1\}^{6\times 5}$ from the training set. Entry $M_{\pi,c}$ is one if some parent of abstraction $\pi$ has a child of abstraction $c$. Any all-zero row (a parent level unseen in training) is set to all ones, so unseen parents permit every child. Following the semantic loss of Xu et al. \cite{xu2018semantic}, the logic loss is the negative log of the probability mass the model places on permitted child levels: 
\begin{equation}
\mathcal{L}_{\text{logic}} = -\frac{1}{N}\sum_{i=1}^{N} \log \sum_{c=1}^{5} p_{ic}\, M_{\pi_i, c}.
\end{equation}
It is zero when all probability mass is assigned to hierarchy-consistent classes. The supervised term is a class-weighted cross-entropy that counters imbalance, with weights set by inverse class frequency,
\begin{equation}
w_c=\frac{N}{C\,\max(n_c,1)},\qquad
\mathcal{L}_{\text{CE}}=-\frac{1}{N}\sum_{i=1}^{N} w_{y_i}\,\log p_{i,y_i},
\end{equation}
where $n_c$ is the training count of class $c$ and $C{=}5$. The total objective combines the two with a fixed weight $\lambda{=}0.5$:
\begin{equation}
\mathcal{L}=\mathcal{L}_{\text{CE}}+\lambda\,\mathcal{L}_{\text{logic}}.
\label{eq:total}
\end{equation}
Configurations without the logic loss set $\lambda{=}0$.


\begin{algorithm}[!t]
\caption{Training a hierarchy-aware head}
\label{alg:train}
\begin{algorithmic}[1]
\Require train set $\mathcal{D}$, validation $\mathcal{V}$, head type, logic weight $\lambda$
\State class weights $w_c\gets N/(C\max(n_c,1))$ from $\mathcal{D}$
\If{$\lambda>0$} build $\mathbf{M}$ from parent--child pairs in $\mathcal{D}$ \EndIf
\State initialize $\theta$; $\;\text{best}\gets-\infty$; $\;\theta^\star\gets\theta$
\For{epoch $=1$ to $E$}
  \For{minibatch $B\subset\mathcal{D}$}
    \State $\boldsymbol{\ell}\gets$ forward pass (Eqs.~(1)--(6)) for $B$
    \State $\mathcal{L}\gets\mathcal{L}_{\text{CE}}+\lambda\,\mathcal{L}_{\text{logic}}$ \Comment{Equation \ref{eq:total}}
    \State clip $\lVert\nabla\theta\rVert\le 1$; AdamW step; scheduler step
  \EndFor
  \State $v\gets$ weighted F1 on $\mathcal{V}$
  \If{$v>\text{best}$} $\text{best}\gets v$; $\;\theta^\star\gets\theta$ \EndIf
\EndFor
\State \Return $\theta^\star$
\end{algorithmic}
\end{algorithm}

\section{Experimental Procedure}
\label{sec:experiment}

\subsection{Dataset and Hierarchy-Aware Preprocessing}
The dataset used in this study is derived from an improved version of the MITRE Common Weakness Enumeration (CWE) dataset, a repository that is continuously updated and maintained to incorporate newly identified software vulnerabilities and attack patterns. The export \footnote{https://cwe.mitre.org/data/slices/1000.html} contains \texttt{944} data points across \texttt{23} columns, of which we retain four for the experiments, namely \texttt{CWE-ID}, \texttt{Name}, \texttt{Weakness Abstraction}, and \texttt{Description}. The \texttt{Weakness Abstraction} column takes five unique values, and the class frequencies are Base with 524 samples, Variant with 292, Class with 111, Pillar with 10, and Compound with 7. All five abstraction classes are retained for classification. The Name and Description fields are concatenated with a \texttt{[SEP]} token after noise patterns are removed and whitespace is trimmed; the \texttt{Weakness Abstraction} labels are encoded as integers (0--4), and the text is tokenized with the BertTokenizer. The data are split into 75\% training and 25\% testing sets, and all inputs are padded or truncated to a maximum sequence length of 128 tokens.

Each CWE lists a ChildOf link to a parent CWE, and we look up that parent's own abstraction level. This gives a coarse structural feature with six categories, namely the five levels plus a bucket for parents outside the slice. The feature is predictive because Base parents tend to have Variant children, Class parents tend to have Base children, and roots map to Pillars. We use the parent's abstraction level rather than the raw parent identifier, so the model cannot memorize a near-unique id per row.

\subsection{Encoder and Parent Fusion}
The encoder is SecureBERT \cite{aghaei2022securebert}, a RoBERTa\cite{liu2019roberta} model pre-trained on security text, which we fine-tune end to end so that the representation adapts to the abstraction-classification objective rather than staying frozen at its pre-trained state. For each input, we take the pooled \texttt{[CLS]} vector, a 768-dimensional summary of the concatenated Name and Description text. In parallel, the parent-abstraction category, namely the abstraction level of the CWE reached through the \texttt{ChildOf} link, is mapped to a learned 24-dimensional embedding. We concatenate the two, giving a 792-dimensional fused vector, and project it down to 256 dimensions with a single linear layer. This fusion injects a coarse structural prior into every representation because the parent's abstraction level is predictive of the child's, while the low embedding width keeps the prior from dominating the 768-dimensional text signal.

\subsection{Classification Heads}
The 256-dimensional fused vector passes through one of four interchangeable heads before a final linear classifier, which lets us isolate the effect of the head while holding the encoder, the fusion, and the classifier fixed. The Linear head is the identity map and serves as the baseline. The Neural ODE head treats the vector as the initial state of an ordinary differential equation and integrates it from $t{=}0$ to $t{=}1$ with a hand-written fourth-order Runge--Kutta (RK4) scheme at a fixed step of 0.1, that is, ten steps per forward pass. We implement the solver by hand because the adjoint solver in \texttt{torchdiffeq} forces \texttt{float64} tolerances that the Apple MPS backend rejects. The Hamiltonian head splits the state into position and momentum halves, learns a scalar energy $H$ defined over them, and integrates Hamilton's equations, $\dot{q} = \partial H/\partial p$ and $\dot{p} = -\partial H/\partial q$, with the same RK4 solver. 
The vector field is obtained by autograd on $H$, incorporating Hamiltonian structure without guaranteeing exact symplecticity or energy conservation under standard RK4 integration.
The KAN head is a FastKAN \cite{li2024kolmogorov} layer in which each edge learns a sum of Gaussian radial basis functions (RBFs) over a fixed grid plus a SiLU (Sigmoid Linear Unit) base term. 


\subsection{Model Training}
The models are fine-tuned for $E{=}20$ epochs with a batch size of 8 using the AdamW optimizer, with a learning rate of 2e-5 on the encoder and 1e-3 on the head, a weight decay of 0.01, and a linear schedule that warms up over the first ten percent of steps and decays linearly thereafter. The gradient norm is clipped at 1.0, and the checkpoint with the best validation weighted F1 is retained and then evaluated on the test set. The full procedure is stated in Algorithm \ref{alg:train}.


We use SecureBERT (RoBERTa-base; 124.8M parameters) with a maximum sequence length of 128, five parent categories with 24-dimensional embeddings, a 256-dimensional projection, and dropout of 0.3. The ODE head uses a $256\!-\!256\!-\!256$ Tanh MLP and 10 RK4 steps of size 0.1. The Hamiltonian head splits the state into 128-dimensional $\mathbf{q}$ and $\mathbf{p}$ components and uses a $256\!-256\!-\!256\!-\!1$ Tanh energy MLP with RK4 step size 0.1. The KAN head uses eight grid points over $[-2,2]$ and SiLU activation. Training uses class-weighted cross-entropy with logic weight $\lambda=0.5$ (0 when disabled), AdamW with weight decay 0.01, encoder/head learning rates of $2\times10^{-5}/10^{-3}$, 10\% warmup followed by linear decay, 20 epochs, batch size 8, and gradient clipping at 1.0. Evaluation uses a stratified 75:25 split, reserves 12\% of the training set for validation, and includes five seeds per configuration and $3\times5$ stratified cross-validation. All runs use \texttt{PyTorch 2.7}, \texttt{Transformers 4.57}, \texttt{scikit-learn 1.6}, and \texttt{SciPy 1.15} on the Apple MPS backend. 


\subsection{Compute}

All experiments are conducted on a single Apple M-series laptop using the MPS backend. Under the linear head, the model comprises 124.851M parameters, of which 124.646M reside in the SecureBERT encoder and only 0.205M in the fusion, projection, and classifier layers. The remaining heads add a modest parameter count on top of this baseline, raising the total to 125.442M for the KAN head and 124.983M for the Hamiltonian head, while the Neural ODE head contributes an additional 0.197M.

\section{Results}
\label{sec:result}
\subsection{Main comparison and baselines}

Table~\ref{tab:overall} reports test performance averaged over five seeds, with standard deviations for F1. A reported hierarchy-aware RoBERTa baseline achieves 0.76 weighted F1 \cite{chhetri2026mitigating}. The parent prior provides the largest gain, raising SecureBERT macro F1 from 0.412--0.434 to 0.630--0.644 across heads. The weighted--macro F1 gap narrows from about 0.30 to 0.13, consistent with improved tail-class performance. With the prior, differences among heads are small; KAN + logic achieves the highest SecureBERT accuracy (0.786) and weighted F1 ($0.779\pm0.022$). The logic loss has mixed effects: it slightly improves KAN, raises ODE weighted F1 from 0.745 to 0.764, leaves Linear nearly unchanged, and lowers Hamiltonian weighted F1 from 0.774 to 0.762. For KAN, it also reduces the weighted-F1 standard deviation from 0.035 to 0.022. RoBERTa with KAN + logic achieves the highest overall accuracy (0.796) and weighted F1 ($0.789\pm0.010$), while macro F1 ($0.635\pm0.044$) remains within the SecureBERT range. These results support the prior's benefit across backbones, with smaller, head-dependent gains from logic.

\begin{table}[htpb]   
 \caption{Overall test results of all models (mean $\pm$ sd, $n{=}5$ seeds; sd shown for F1). Precision (P), recall (R), and F1 are grouped into weighted and macro averages. Rows vary by classification head and logic loss. Bold marks the best with-prior results and the two models used for robustness tests (Linear and KAN + logic).}
    \label{tab:overall}
\centering
\footnotesize
\renewcommand{\arraystretch}{1.25}
\setlength{\tabcolsep}{6pt}
\begin{tabular}{@{}lcccccccc@{}}
    \toprule
     & & & \multicolumn{3}{c}{\bf Weighted} & \multicolumn{3}{c}{\bf Macro} \\
    \cmidrule(lr){4-6}\cmidrule(lr){7-9}
    Head & $n$ & Acc & P & R & F1 & P & R & F1 \\
    \midrule
    \multicolumn{9}{l}{\textbf{SecureBERT encoder, no hierarchy prior}} \\
    Linear      & 5 & 0.725 & 0.723 & 0.725 & $0.719\pm0.020$ & 0.420 & 0.412 & $0.412\pm0.014$ \\
    ODE         & 5 & 0.747 & 0.741 & 0.747 & $0.734\pm0.014$ & 0.438 & 0.401 & $0.413\pm0.015$ \\
    Hamiltonian & 5 & 0.738 & 0.732 & 0.738 & $0.727\pm0.019$ & 0.467 & 0.419 & $0.434\pm0.069$ \\
    KAN         & 5 & 0.725 & 0.721 & 0.725 & $0.715\pm0.013$ & 0.434 & 0.411 & $0.414\pm0.029$ \\
    \midrule
    \multicolumn{9}{l}{\textbf{SecureBERT encoder, with hierarchy prior}} \\
    \textbf{Linear}      & 5 & 0.764 & 0.767 & 0.764 & $0.762\pm0.021$ & 0.639 & 0.642 & $0.638\pm0.014$ \\
    ODE                  & 5 & 0.744 & 0.766 & 0.744 & $0.745\pm0.030$ & 0.624 & 0.654 & $0.630\pm0.013$ \\
    Hamiltonian          & 5 & 0.781 & 0.777 & 0.781 & $0.774\pm0.038$ & 0.653 & 0.643 & $0.644\pm0.036$ \\
    KAN                  & 5 & 0.784 & 0.789 & 0.784 & $0.776\pm0.035$ & 0.661 & 0.647 & $0.644\pm0.021$ \\
    Linear + logic       & 5 & 0.765 & 0.762 & 0.765 & $0.761\pm0.027$ & 0.639 & 0.635 & $0.635\pm0.020$ \\
    ODE + logic          & 5 & 0.767 & 0.780 & 0.767 & $0.764\pm0.043$ & 0.643 & 0.658 & $0.643\pm0.021$ \\
    Hamiltonian + logic  & 5 & 0.764 & 0.764 & 0.764 & $0.762\pm0.026$ & 0.640 & 0.643 & $0.640\pm0.020$ \\
    \textbf{KAN + logic} & 5 & \textbf{0.786} & 0.785 & 0.786 & $\mathbf{0.779\pm0.022}$ & 0.665 & 0.638 & $\mathbf{0.644\pm0.013}$ \\
    \midrule
    \multicolumn{9}{l}{\textbf{RoBERTa-Base encoder, with hierarchy prior (generalization check)}} \\
    Linear         & 5 & 0.768 & 0.766 & 0.768 & $0.758\pm0.035$ & 0.650 & 0.620 & $0.622\pm0.032$ \\
    KAN + logic    & 5 & 0.796 & 0.790 & 0.796 & $0.789\pm0.010$ & 0.663 & 0.623 & $0.635\pm0.044$ \\
    \bottomrule
    \end{tabular}

\end{table}



\subsection{Robustness under cross-validation}
\label{sec:cv}

To confirm the hierarchy-aware gain is not tied to one partition, we evaluated the two top configurations under three repeats of stratified five-fold cross-validation. This uses 15 folds with shared fold assignments, so the comparison is paired (Table \ref{tab:cv}). Both stay strong, at 0.779 and 0.757 weighted F1, well above the 0.72 non-hierarchy baseline. The linear-plus-parent head is marginally ahead across folds (gap 0.022, paired $t$ $p{=}0.043$, Wilcoxon $p{=}0.095$), and the two achieve similar macro F1 scores (0.626 vs 0.616, $p{=}0.43$). The hierarchy-aware approach is therefore robust to how the data is split, and the accuracy differences among heads are small enough that the head can be selected based on interpretability.

\begin{table}[h]
    \caption{Repeated stratified cross-validation (3 repeats $\times$ 5 folds, $n{=}15$ paired folds). Both hierarchy-aware configurations stay well above the 0.72 non-hierarchy baseline.}
    \label{tab:cv}
    \centering
\small
\renewcommand{\arraystretch}{1.25}
\setlength{\tabcolsep}{12pt}
\begin{tabular}{@{}lcc@{}}
    \toprule
    \multicolumn{1}{c}{\bf Config} & \multicolumn{1}{c}{\bf Weighted F1} & \multicolumn{1}{c}{\bf Macro F1} \\
    \midrule
    Parent + Linear      & $\mathbf{0.779 \pm 0.036}$ & $\mathbf{0.626 \pm 0.039}$ \\
    Parent + KAN + logic & $0.757 \pm 0.044$          & $0.616 \pm 0.039$ \\
    \midrule
    paired $t$-test $p$  & 0.043 & 0.43 \\
    Wilcoxon $p$         & 0.095 & 0.45 \\
    \bottomrule
    \end{tabular}
\end{table}

\subsection{Performance Across Encoders}

The hierarchy-aware gain transfers across encoders and shows that the structural prior rather than the security-specific pretraining carries the task. We re-ran the two decision-critical configurations on two additional backbones. These were the hierarchy-aware Linear baseline and the best head (KAN + logic), and running every head on a second encoder would have added cost without changing the question. On \texttt{roberta-base} the recipe lands in the same band as SecureBERT at 0.758 and 0.789 weighted F1 (Table \ref{tab:overall}, lower block). On \texttt{bert-base-uncased} we ran the full $3\times5$ cross-validation with and without the prior on the folds of Section \ref{sec:cv} (Table \ref{tab:enc}). Here the prior is again decisive and adds 0.053 weighted F1 (paired $t$, $p{=}0.0001$) and 0.197 macro F1 ($p{<}0.001$), which is the same large effect seen on SecureBERT. The choice of encoder matters far less, because SecureBERT with the prior exceeds BERT with the prior by only 0.014 weighted F1 and that gap is not significant ($p{=}0.20$). Finally, plain BERT under cross-validation reaches only 0.712 weighted F1, the lowest configuration in the study, which reinforces that the prior rather than the encoder sets the performance level.

\begin{table}[h]
\caption{Cross-validated encoder and prior comparison ($3\times5$ folds, mean $\pm$ sd). The parent prior helps every encoder and dominates the choice of encoder.}
\label{tab:enc}
\centering
\small
\renewcommand{\arraystretch}{1.25}
\setlength{\tabcolsep}{12pt}
\begin{tabular}{@{}llcc@{}}
\toprule
\multicolumn{1}{c}{\bf Encoder} & \multicolumn{1}{c}{\bf Prior} & \multicolumn{1}{c}{\bf Weighted F1} & \multicolumn{1}{c}{\bf Macro F1} \\
\midrule
BERT       & no  & $0.712 \pm 0.037$ & $0.394 \pm 0.025$ \\
BERT       & yes & $0.765 \pm 0.039$ & $0.592 \pm 0.080$ \\
SecureBERT & yes & $\mathbf{0.779 \pm 0.036}$ & $\mathbf{0.626 \pm 0.039}$ \\
\bottomrule
\end{tabular}
\end{table}

\subsection{Hierarchy-aware evaluation}

The weighted and macro F1 treat the five levels as unrelated, but the levels lie on a specificity axis, so a Base predicted as Variant is a near miss whereas a Base predicted as Pillar is a gross error. Following the principles of hierarchy-aware evaluation for text classification \cite{plaud2024revisiting}, the axis is derived automatically from the CWE hierarchy. The mean \texttt{ChildOf} depth of the nodes at each level orders them from abstract to specific as Pillar (0.0), Class (1.5), Compound (2.3), Base (2.3), and Variant (3.1), with no hand-defined groupings. Scoring predictions by distance along this axis (Table \ref{tab:hiereval}) shows that the errors are overwhelmingly near misses. Adjacent-tolerant accuracy, which credits a prediction that lands within one level of the truth, is 0.924 for both top models, against exact accuracy of 0.792 and 0.750, respectively. The mean abstraction distance of an error is roughly 1.3 to 1.4 on a 0--4 scale, and about two-thirds of errors are to an adjacent level. In taxonomy terms, the model is close even when the exact level is wrong, and the two heads are indistinguishable on this axis. This is the signal a downstream mapping step needs, because the abstraction estimate is rarely off by more than one level.

\begin{table}[h]
\caption{Single run hierarchy-aware evaluation on the fixed test split, using level ranks derived automatically from mean CWE \texttt{ChildOf} depth. Adjacent-tolerant accuracy credits a prediction within one abstraction level of the truth. Distances are on a 0--4 scale.}
\label{tab:hiereval}
\centering
\small
\renewcommand{\arraystretch}{1.25}
\setlength{\tabcolsep}{10pt}
\begin{tabular}{@{}lcccc@{}}
\toprule
\multicolumn{1}{c}{\bf Model} & \multicolumn{1}{c}{\bf Exact} & \multicolumn{1}{c}{\bf Adj.-tol.} & \multicolumn{1}{c}{\bf Mean err.} & \multicolumn{1}{c}{\bf Adj. err.} \\
      & \multicolumn{1}{c}{\bf acc}   & \multicolumn{1}{c}{\bf acc}       & \multicolumn{1}{c}{\bf dist}      & \multicolumn{1}{c}{\bf frac} \\
\midrule
Parent + Linear      & 0.792 & \textbf{0.924} & 1.39 & 0.63 \\
Parent + KAN + logic & 0.750 & \textbf{0.924} & 1.32 & 0.69 \\
\bottomrule
\end{tabular}
\end{table}

\subsection{Per-class behavior}

\begin{figure}[htbp]
\centering
\includegraphics[width=\linewidth]{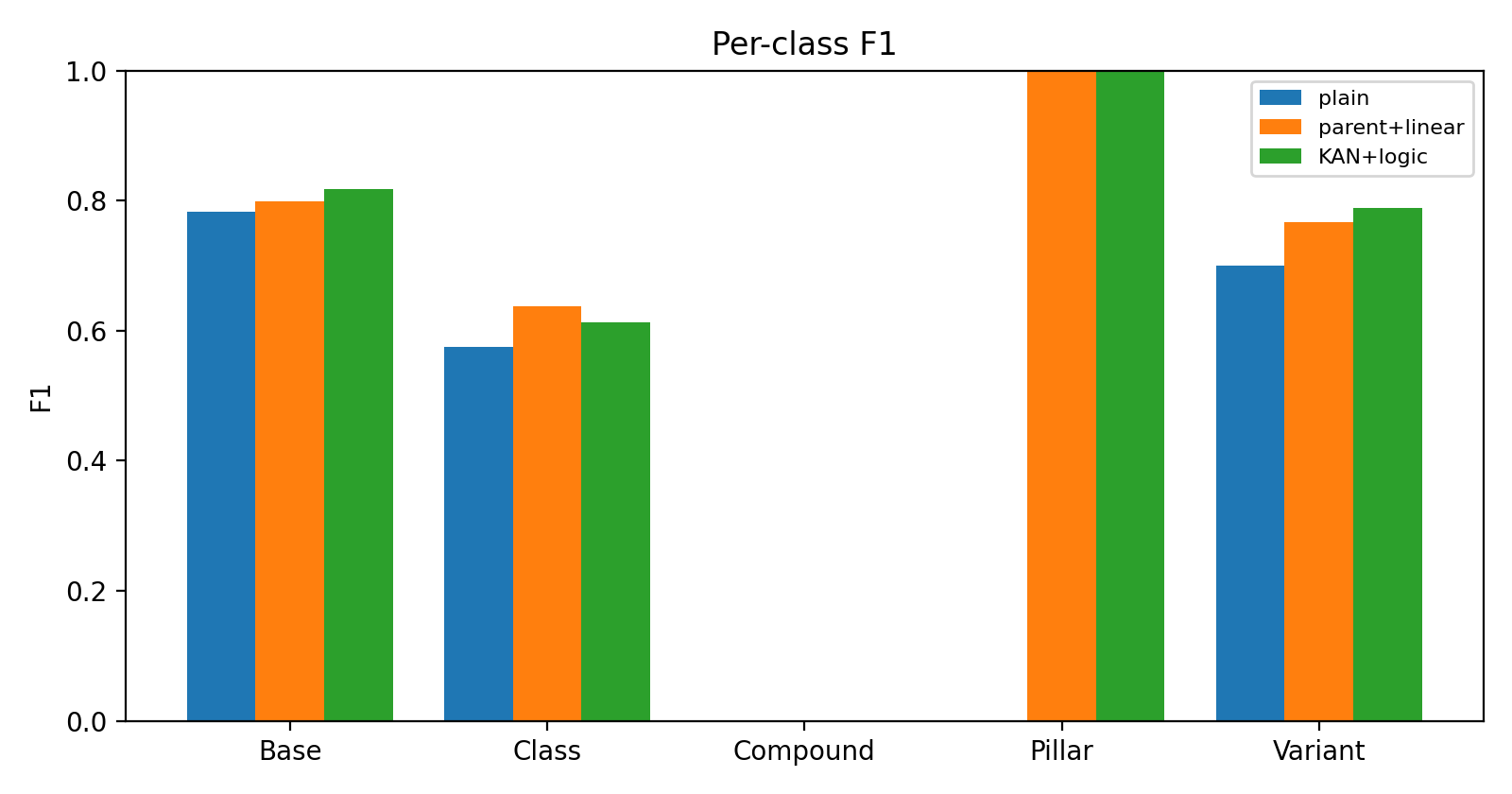}
\caption{Per-class F1 for the plain, parent-plus-linear, and KAN-plus-logic models. Gains land in Base and Variant. Compound and Pillar behavior follows Table \ref{tab:perclass}.}
\label{fig:perclass}
\end{figure}

\begin{figure}[htbp]
\centering
\includegraphics[width=1.0\textwidth]{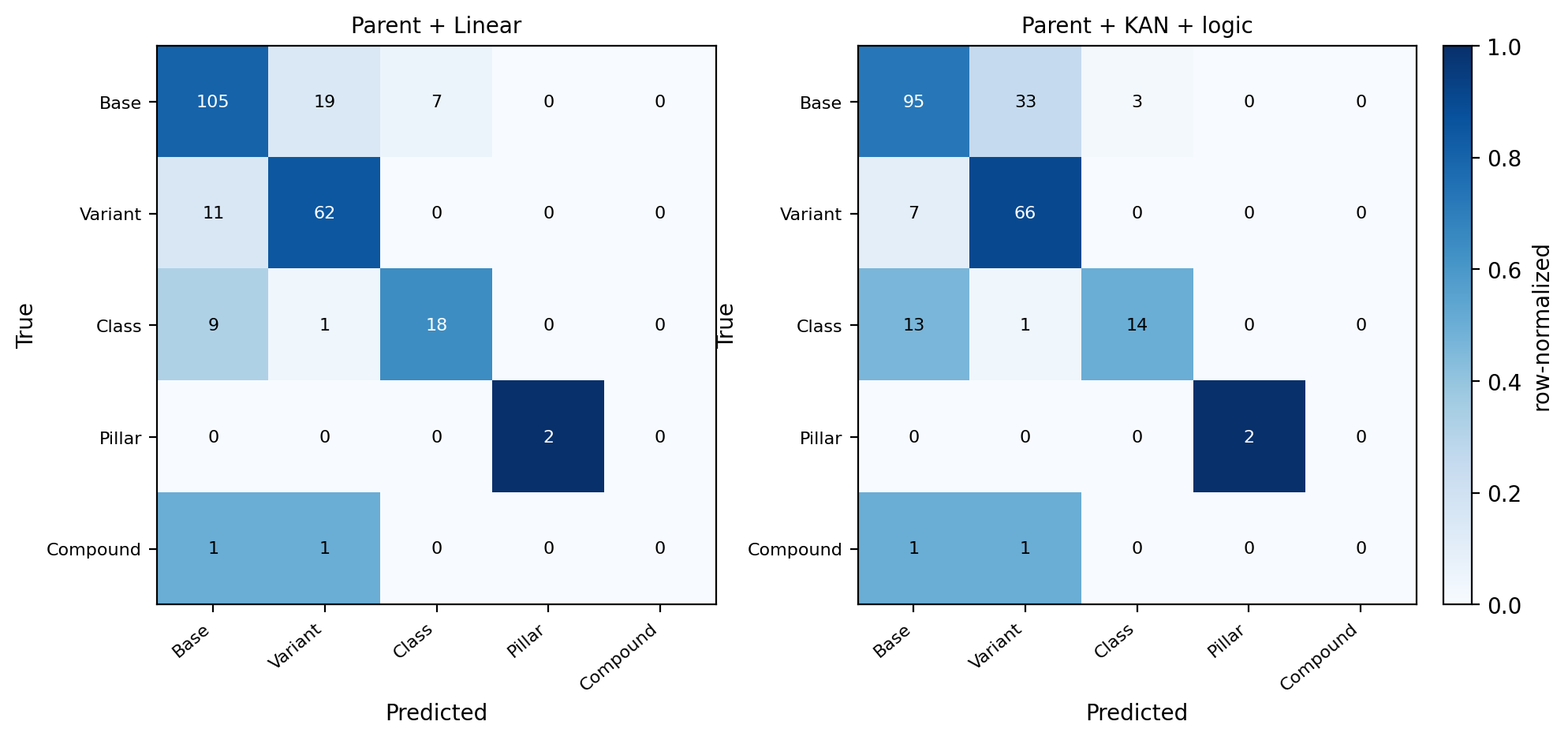}
\caption{Row-normalized confusion matrices for the two
hierarchy-aware models. The numerical entries represent
prediction counts, while color intensity indicates
row-normalized proportions. The KAN + logic model
(right) misclassifies more Base examples as Variant
than the linear baseline (left).}
\label{fig:confusion}
\end{figure}

Table \ref{tab:perclass} reports per-class precision, recall, and F1 for three reference models, shown as F1 bars in Figure \ref{fig:perclass}. In addition to Table \ref{tab:confusion}, Figure \ref{fig:confusion} gives the confusion matrices of linear and KAN as counts and as row-normalized rates. The parent prior improves Class (F1 0.58 to 0.63) and Pillar (0.00 to 1.00), while Compound stays at zero. However, since Pillar and Compound each contain only two test samples, these results are insufficient to determine how well the model performs on rare classes. Between the two hierarchy-aware models the differences are small and run in both directions. The KAN + logic head raises Variant recall, whereas the Linear head holds Variant precision slightly higher (Figure \ref{fig:confusion}), a minor shift in the error distribution between two closely matched models.

\begin{table}[h]
\caption{Per-class precision, recall, and F1 (mean over seeds) for the three models. Support is the fixed test count.}
\label{tab:perclass}
\centering
\small
\renewcommand{\arraystretch}{1.20}
\setlength{\tabcolsep}{12pt}
\begin{tabular}{@{}llccc@{}}
\toprule
\multicolumn{1}{c}{\bf Model} & \multicolumn{1}{c}{\bf Class} & \multicolumn{1}{c}{\bf P} & \multicolumn{1}{c}{\bf R} & \multicolumn{1}{c}{\bf F1} \\
\midrule
No parent, Linear & Base (131) & 0.75 & 0.82 & 0.78 \\
 & Variant (73) & 0.78 & 0.64 & 0.70 \\
 & Class (28) & 0.57 & 0.60 & 0.58 \\
 & Pillar (2) & 0.00 & 0.00 & 0.00 \\
 & Compound (2) & 0.00 & 0.00 & 0.00 \\
\midrule
Parent, Linear & Base (131) & 0.80 & 0.79 & 0.80 \\
 & Variant (73) & 0.77 & 0.77 & 0.77 \\
 & Class (28) & 0.62 & 0.65 & \textbf{0.63} \\
 & Pillar (2) & 1.00 & 1.00 & \textbf{1.00} \\
 & Compound (2) & 0.00 & 0.00 & 0.00 \\
\midrule
Parent, KAN+logic & Base (131) & 0.80 & 0.84 & 0.82 \\
 & Variant (73) & 0.79 & 0.80 & 0.79 \\
 & Class (28) & 0.73 & 0.55 & \textbf{0.61} \\
 & Pillar (2) & 1.00 & 1.00 & \textbf{1.00} \\
 & Compound (2) & 0.00 & 0.00 & 0.00 \\
\bottomrule
\end{tabular}
\end{table}

\begin{table}[h]
\caption{Test confusion matrices (raw counts, rows are true labels) for the two models. Left: Parent + Linear. Right: Parent + KAN + logic.}
\label{tab:confusion}
\centering
\small
\renewcommand{\arraystretch}{1.25}
\setlength{\tabcolsep}{5pt}
\begin{tabular}{lccccc}
\multicolumn{6}{c}{\textbf{(a) Parent + Linear}} \\
\toprule
True$\downarrow$ & Ba & Va & Cl & Pi & Co \\
\midrule
Base     & \textbf{105} & 19 & 7  & 0 & 0 \\
Variant  & 11  & \textbf{62} & 0  & 0 & 0 \\
Class    & 9   & 1  & \textbf{18} & 0 & 0 \\
Pillar   & 0   & 0  & 0  & \textbf{2} & 0 \\
Compound & 1   & 1  & 0  & 0 & \textbf{0} \\
\bottomrule
\end{tabular}
\quad
\begin{tabular}{lccccc}
\multicolumn{6}{c}{\textbf{(b) Parent + KAN + logic}} \\
\toprule
True$\downarrow$ & Ba & Va & Cl & Pi & Co \\
\midrule
Base     & \textbf{95} & 33 & 3  & 0 & 0 \\
Variant  & 7  & \textbf{66} & 0  & 0 & 0 \\
Class    & 13 & 1  & \textbf{14} & 0 & 0 \\
Pillar   & 0  & 0  & 0  & \textbf{2} & 0 \\
Compound & 1  & 1  & 0  & 0 & \textbf{0} \\
\bottomrule
\end{tabular}
\end{table}


\subsection{Qualitative error analysis}
The dominant error is Base against Variant. Of around 60 test mistakes, 40 fall between these two levels, and the model is confident when it makes them (Table \ref{tab:errors}), with predicted-level probabilities of 0.97, 0.95, 0.95, and 0.89 on four of the five cases. This pattern is expected, because Base and Variant describe the same weakness at different levels of specificity, so their descriptions read almost alike and the lexical signal that separates them is weak. 


Two properties of these errors matter for how the framework should be used downstream. First, they are systematic rather than random, since each one is the modal child level of the given parent. As a result, they can be predictable from the parent feature alone and could in principle be flagged for review. Second, they are confined to a single step on the abstraction axis, which is consistent with Table \ref{tab:hiereval} where the mean error distance is about 1.3 to 1.4 on a 0--4 scale. The model's least certain boundary is where the single low-confidence example (0.56) is located, indicating that a confidence threshold would identify ambiguous errors but not confident systematic ones. 


\begin{table}[htbp]
\caption{Representative confident Base/Variant errors
from the KAN + logic model. ``Conf'' denotes the
softmax probability assigned to the incorrectly
predicted abstraction level.}
\label{tab:errors}
\centering
\small
\renewcommand{\arraystretch}{1.30}
\setlength{\tabcolsep}{7pt}
\begin{tabularx}{\textwidth}
{@{}>{\raggedright\arraybackslash}Xllll@{}}
\toprule
\textbf{CWE (Name)} &
\textbf{Parent} &
\textbf{True} &
\textbf{Pred} &
\textbf{Conf} \\
\midrule
Improper Neutralization in a Template Engine
& Base & Base & Variant & 0.97 \\

Improper Restriction of XML External Entity Ref.
& Class & Base & Variant & 0.95 \\

Missing Initialization of a Variable
& Class & Variant & Base & 0.95 \\

Classic Buffer Overflow (buffer copy, no size check)
& Base & Base & Variant & 0.89 \\

Use of RSA Algorithm without OAEP
& Class & Variant & Base & 0.56 \\
\bottomrule
\end{tabularx}
\end{table}
\section{Discussion}
\label{sec:discussion}

The parent-abstraction prior drives HANS's gains, raising macro F1 from 0.412 to 0.638, with improvements across cross-validation and three encoders. KAN with logic achieves the best single-split accuracy while retaining per-edge interpretability. Small accuracy differences among heads favor choosing them for secondary properties, such as KAN interpretability or Hamiltonian structural bias. Within the evaluated setting, the structural prior contributes more than added head capacity. However, further investigation using a parent-only baseline is needed to assess the contribution of textual information beyond structural priors.

Hard hierarchy masking at inference changed none of the 236 test predictions, with or without logic loss. Thus, predictions were already hierarchy-consistent, allowing downstream mapping without a separate projection or an accuracy trade-off. Consistency without logic loss also shows that this behavior cannot be attributed solely to the differentiable logic term.
In Cyber-physical Systems (CPS) and Internet of Things (IoT) applications, parent-abstraction level can be obtained from CWE taxonomy when parent weakness is known. However, this information may not be always available for newly identified weaknesses whose parent relationships have yet to be defined.

\section{Conclusion}
\label{sec:conclusion}

This paper presented HANS, a hierarchy-aware neuro-symbolic framework combining a domain transformer, a parent-abstraction prior, a differentiable logic constraint, and interchangeable classification heads. With KAN, the prior raises SecureBERT's weighted F1 from 0.715 to 0.776 and macro F1 from 0.414 to 0.644, although rare-class performance remains inconclusive due to limited support. Gains persist across repeated cross-validation and three encoders, including increases of 0.053 weighted and 0.197 macro F1 on BERT ($p{\le}0.001$). KAN with logic achieves the highest mean fixed-split accuracy among SecureBERT configurations (0.786) and the overall maximum with RoBERTa (0.796), while providing per-edge interpretability. The evaluated predictions remain hierarchy-consistent without decoding-time constraints. Small differences among heads suggest choosing them for interpretability or other operational needs. Future work should investigate parent-only baselines, evaluate HANS beyond the five abstraction levels, test CVE-to-CWE mapping where parent information is available at inference, and address Base--Variant confusion through targeted classification or confidence-gated review.

\section*{Acknowledgment} 
This research is supported partially by the U.S. National Science Foundation (Award\#: 2319802).

\bibliography{refs}{}
\bibliographystyle{plain}

\end{document}